\documentclass[manuscript,screen,nonacm]{acmart}
\usepackage{graphicx}
\usepackage{array}
\usepackage{tabularx}
\usepackage{booktabs}
\usepackage{multirow}
\usepackage{subcaption}

\AtBeginDocument{%
  }
    
\begin{document}

\title{``Human'' by What Standard? How AI Humanizers Enact Human-Like Writing}

\author{Vivian Ye}
\email{vy55@cornell.edu}
\affiliation{%
  \institution{Cornell University}
  \city{Ithaca}
  \country{United States}
}

\author{Vyoma Raman}
\email{vr359@cornell.edu}
\affiliation{%
  \institution{Cornell Tech}
  \city{New York}
  \country{United States}
}

\author{Angelina Wang}
\email{angelina.wang@cornell.edu}
\affiliation{%
 \institution{Cornell Tech}
 \city{New York}
 \country{United States}
}

\begin{abstract}
With AI use growing and AI-generated text increasingly met with suspicion, AI humanizers have become a common way to make writing appear ``human-like'' and evade AI detectors. These tools claim to bring characteristics of ``human'' writing to text, and while prior work has studied their effectiveness against AI detectors, little is known about what they actually do to text. This matters because AI humanizers are widely used, even independent of effectiveness: text they produce propagates into written language as ostensibly human writing, which may influence how human writing is perceived or understood. Given the broad diversity of human writing, the premise that there is a single set of characteristics that makes text appear ``human'' is questionable. We examine the outputs of four popular AI humanizers using input texts from seven varieties of English (e.g., Nigerian English, Jamaican English) and four levels of AI intervention (e.g., fully AI-generated, AI-edited). First, we find that AI humanizers are marketed on their websites primarily as making text more ``human-like,'' positioning their outputs as a standard of human writing. However, we show they fall short of this claim. Second, AI humanizers substantially rewrite even text written by humans, already undermining part of their own premise, with a character-level edit distance ranging from 0.26 to 0.64 depending on the AI humanizer. Third, rather than converging on a ``human'' style, each AI humanizer introduces its own distinct style. Finally, while AI humanizers have mixed effects on aggregate linguistic diversity, they erode differences between English varieties: a classifier trained to identify which English variety a text is written in drops from 60\% accuracy on human-written text to 51\% on the same texts after AI humanization. Ultimately, we question the premise of ``humanizing'' text and caution against allowing AI humanizers to narrow what is recognized as legitimate human writing.
\end{abstract}




\received{3 November 2026}

\maketitle

\section{Introduction}
\begin{figure}
\centering
\includegraphics[width=1\linewidth]{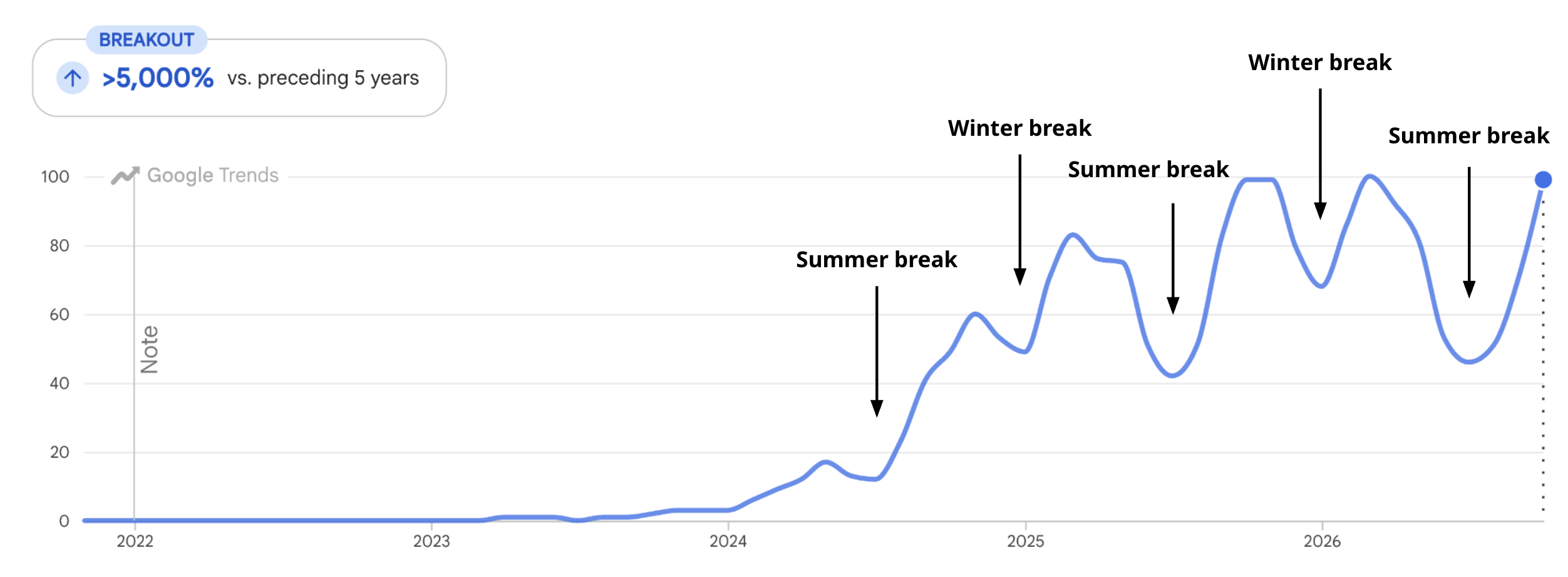}
\caption{\textbf{Google Trends search interest in ``AI humanizer.''} Growth from near zero in 2022 to peak popularity by late 2026 that is still rising, with recurring dips during school breaks (indicated through added annotations). The y-axis represents relative search interest, where 100 is peak popularity.}
\label{fig:time}
\end{figure}

As of December 2026, an exact-phrase Google search for ``AI humanizer'' returns over two million results, including dozens of tools that claim to make text ``human-like'' and promotional videos from YouTube and TikTok influencers with up to tens of millions of views. AI humanizers are a new category of tools that claim to make AI-generated text undetectable by rewriting it to resemble human writing, and they have become increasingly popular across educational and professional contexts: students use them to avoid accusations of using AI in their work \cite{nbc2026, deepview2026, forbes2025}, and marketers use them to generate content that sounds more natural \cite{fxnews2026, copilot}. We follow \citet{giray2026} to define an AI humanizer as a tool that employs artificial intelligence to modify content, usually AI-generated, to circumvent AI detection tools.\footnote{We note that the term itself is ambiguous, as ``AI'' may refer to the method of humanization, the text to be humanized, or both.} Likely in response to both AI-based detectors of AI text \cite{npr2026} and human disinterest in AI text \cite{forbes2026}, Google Trends data shows that in 2024, interest in ``AI humanizer'' grew 3,100\% compared to the year before (Fig.~\ref{fig:time}). Interestingly, we see that this search interest roughly follows the academic calendar, declining during school breaks. Combined with the finding from prior work that searches are disproportionately made in countries such as the Philippines, Rwanda, Ethiopia, Kenya, and Sri Lanka~\cite{giray2026}, it appears that many users are students and individuals from the Global South. 

This geographic clustering could be due to uneven usage of AI tools for writing but also raises important questions about whose writing is perceived as sufficiently ``human'' in the first place. Early work reported that AI detectors disproportionately flag writing by non-native English writers \cite{liang2023gpt}, although subsequent studies with newer versions of AI detectors have not consistently replicated this effect \cite{jiang2024, alali2026}. Independent of AI detectors, many popular AI ``tells'' --- \textit{delve}, triads, dense transitions, contrastive parallelism --- are also conventions of the formal English taught across former British colonies. \citet{nyt2026}, a Kenyan writer accused of sounding like ChatGPT, argues that this recasts postcolonial writers' trained register as machine-like, leaving AI humanizers to sell them a way to ``rough [their] English back up.'' The labor of proving authorship may thus be unequally demanded \cite{kadoma2025}, and AI humanizers, in promising to resolve it, implicitly assume that it means something distinct to ``write like a human.''

In this work, we study these AI humanizers and their effects on texts representing several varieties of English (e.g., Nigerian English, Jamaican English), as well as texts that are edited or generated with varying levels of AI intervention. Prior work on AI humanizers has primarily questioned their ability to evade AI detectors \cite{lebrun2024, masrour2025}: \citet{karr2026} find that fewer than 4\% of texts AI humanized by Undetectable.ai are flagged by AI detectors, and \citet{alencar-palha2026} find that AI humanizers evade detection more successfully than LLMs prompted directly to make text sound more human. We set aside the question of whether AI humanizers are effective against AI detectors; whether AI humanizers defeat AI detectors, or whether AI detectors are reliable, matters less than that both are already in widespread use and people are changing how they write in response. Together, the four AI humanizer platforms we study report over 70 million users across their full writing tool suites. This adoption is not surprising: users act on folk theories of how these tools work even if these theories are inaccurate~\cite{li2026, raji2022}, especially as AI capabilities change rapidly. Meanwhile, although AI humanizers are popularly understood as tools for evading AI detectors~\cite{giray2026}, they frequently market themselves as making text ``more human,'' but these effects on text remain unexamined. Our question is therefore not whether AI humanizers bypass AI detectors, but what they do to text. This also matters because AI humanizers add a new layer of mediation to an already homogenizing ecosystem. A growing body of literature demonstrates how LLMs homogenize human expression by reducing linguistic and content diversity in both their outputs and the outcomes of complex tasks \cite{padmakumar2024, sourati2025}. AI humanizers present themselves as the step that restores a human quality, but little is known about whether their output reflects the diversity of human expression.

To this end, we study four commercial AI humanizers and how they transform AI-generated, AI-edited, and human text representing seven global varieties of English. First, we find that AI humanizers are marketed primarily as making text more ``human-like'' rather than as evading AI detectors, positioning their outputs as a standard of human writing. However, we show they fall short of this claim. Second, AI humanizers heavily modify AI-assisted text as well as already human-written text, often in equal amounts, despite the apparent contradiction of substantially ``humanizing'' text that was already written by a human. The character-level edit distance for both ranges from 0.26 to 0.64 depending on the AI humanizer, and two of the four rewrite human text more heavily than an LLM prompted directly to edit it for improvements (0.46). Third, rather than converging on a ``human'' style, each AI humanizer introduces its own distinct style, from characteristic vocabulary and phrasing (e.g., Quillbot's Americanisms and GPTHuman's ``There is no [doubt/denying]'' construction) to stylistic signatures that classifiers can identify nearly as accurately as a human writer's English variety. Finally, when breaking down linguistic diversity into three key dimensions of lexical, syntactic, and semantic, we find that AI humanizers have mixed effects across linguistic diversity but reduce the distinguishability of English varieties (e.g., Jamaican English, Philippine English), with English variety classification accuracy declining from 60\% to 51\% after AI humanization. Cumulatively, our work makes the following contributions:

\begin{itemize}
    \item \textbf{We shift the evaluation of AI humanizers from effectiveness at evading AI detectors to effect on human expression}, examining how four popular AI humanizers transform text representing seven global varieties of English and four levels of AI intervention.
    \item \textbf{We provide empirical evidence that AI humanizers create stylistic standardization and reduce linguistic differences}, even as their effects on aggregate linguistic diversity are mixed.
    \item \textbf{We challenge and problematize AI humanizers' stated goal of making text more ``human,''} finding that they fail to preserve human text, suggesting that the ``human'' standard they target is their own rather than one grounded in human writing, and that each imposes a distinct style that does not reflect human diversity.
\end{itemize}

\section{Related Work}
\paragraph{AI Humanizers.}
Most literature on AI humanizers focuses on their ability to bypass AI detection \cite{krishna2023, sadasivan2023, masrour2025}, such as work developing methods to reduce detectability \cite{david2025, cheng2025, lu2023, zhou2024, wang2024, nicks2023}. Some work finds that these AI humanizers can successfully evade detectors such as GPTZero \cite{lebrun2024, masrour2025, russell2025, alencar-palha2026, karr2026, rosenthal2026}, while others find them ineffective, especially after multiple iterations of AI humanization \cite{epaphras2026}. The perceived distinction between human and AI writing can have real consequences, as suspicion of AI use can harm evaluations and hiring decisions \cite{kadoma2025, liang2023gpt, jakesch2022, reif2025}. Prior work on societal impacts of AI humanizers in education highlights risks to academic integrity and critical engagement with writing, as well as use by students to evade AI detection \cite{lucero2026, giray2026}. Further analysis reveals that AI humanizer websites specifically target marketing toward students \cite{roe2026}. Qualitative audits of AI humanizer outputs are limited, but \citet{masrour2025} perform an audit of 19 tools and find distinct tiers of output quality based on how well they preserve meaning and tone, with some tools introducing grammatical errors and distorting meaning. \citet{wang2026} find that AI humanizers frequently modify numbers, dates, person and organization names, and quoted spans present in texts. Compared to this existing literature, rather than anchoring our work on whether AI humanizers are effective at evading AI detectors, which uncritically accepts the boundary these tools draw between human and AI text, we focus on textual features that have consequences with their broader adoption, including the legitimization of only a narrow range of human expression and the erasure of human language patterns that fall outside that.

\paragraph{Homogeneity and Mode Collapse.}
As LLMs are increasingly used to assist or generate writing, their tendency to collapse the diversity of text has attracted growing attention and concern. At the semantic level, LLMs exhibit an inability to generate diverse outputs despite being trained on a comparatively diverse set of source data \cite{jiang2025, padmakumar2024, wu2024}. Moreover, the diversity of new ideas diminishes in groups of people who use the same AI model \cite{anderson2024, franceschelli2025, wenger2026}. At the linguistic level, LLM outputs tend to be more similar to each other than text written by humans, and writing styles tend to cluster by model \cite{smith2025, osullivan2025}. Some work finds that linguistic diversity is reduced when humans write with LLM assistance, which extends to tasks of varying complexity \cite{padmakumar2024, sourati2026, guo2024b}. This homogenization also has cultural dimensions: LLMs show a preference for Western customs and ideals, which erodes cultural nuances and reinforces dominant norms \cite{sourati2025, wang2023}. Similarly, texts written by speakers of different English varieties are more similar when AI is used to edit it \cite{agarwal2025}. The differences in AI-assisted writing can influence readers' perceptions of authors' opinions, competence, and identities \cite{rottger2026}.

\section{Methods}
In our study, we analyze four popular AI humanizers and their effects on three human text datasets covering seven English varieties. We run AI humanizers on text with four different levels of AI intervention: human (i.e., no AI intervention), AI-edited, AI-generated from an outline derived from the human text (AI-GenPartial), and AI-generated from a prompt the human likely received (AI-GenFull).

\subsection{Setup}
\label{sec:3.1}
\paragraph{Datasets.}
We source diverse human text data to understand the effect of AI humanizers on different varieties of English. This is also important because of the concentration of AI humanizer interest in the Global South \cite{giray2026}. We select seven varieties of English\footnote{Following \citet{hudson1996}, we use variety to mean a set of linguistic items with a similar social distribution, i.e., features shared and conventionalized within a community rather than produced by one individual. For English this includes L1 varieties (e.g., African American English), second-language varieties that have stabilized in a community, such as Indian or Nigerian English \cite{kachru1985, schneider2007}, and Englishes shaped by speakers' first languages, such as Chinese English, which \citet{kachru1985} places in the Expanding Circle. Treating Expanding Circle Englishes as varieties rather than as learner language reflects a growing view that the two lie on a continuum rather than forming discrete categories \cite{mukherjee2011}. These varieties are difficult to represent independent of an individual's stage of acquisition, so we limit our analyses to not make claims about individual varieties but rather use varieties to represent a diversity of texts.} with a focus on diversity of geographic spread, language family, and sociohistorical context of English learning. The selected varieties are Philippine English, Nigerian English, Jamaican English, Indian English, Turkish English, Chinese English, and American English.

We compile data from three corpora. The International Corpus of English (ICE) \cite{greenbaum1996} contains a wide range of text domains including academic writing, reportage, and creative writing. ICE represents varieties from countries where English is used as a first or official second language, meaning authors are educated, proficient speakers rather than language learners. We include only student essays and business letters (i.e., emails) to best reflect the use cases of AI humanizers, yielding 25 texts per English variety for Philippine, Nigerian, Jamaican, and American Englishes, with a mean document length of approximately 2,000 words. We show in App. Fig.~\ref{fig:appendix_domains} that these texts do not separate by their use case (i.e., student essay versus business letter) in an embedding space with the content-independent representations of \citet{wegmann2022}. The ETS Corpus of Non-Native Written English \cite{blanchard2014} contains TOEFL essays with a mean document length of approximately 320 words; we use this source for Indian, Turkish, and Chinese Englishes, randomly sampling 100 texts per variety. American English is additionally supplemented with PERSUADE 2.0 \cite{crossley2024}, which contains argumentative essays written by 6th- to 12th- grade students in the United States; from PERSUADE 2.0 we exclude students classified as English Language Learners, as their writing may not reflect American English features, and randomly sample 100 texts.

\paragraph{AI Humanizers.}
We use four AI humanizers to modify texts: GPTHuman, Grammarly, Quillbot, and WriteHuman. We began with a list of twelve candidate AI humanizers (listed in App. Table~\ref{tab:appendix_humanizers}) and selected these four to represent two categories: established writing assistants that introduced AI humanization features to an already expansive suite of writing tools (Grammarly and Quillbot, with 40 million and 25 million self-reported users respectively across all their writing tools), and dedicated AI humanizers (WriteHuman and GPTHuman, with 5 million and 1 million self-reported users respectively). WriteHuman and GPTHuman were chosen over other AI humanizers in the second category because they offered an API and the most cost-effective token pricing. Grammarly and Quillbot were included as their large existing user bases make them particularly relevant to study. However, neither Grammarly nor Quillbot offer a public API, so AI humanization was performed manually (i.e., via copying and pasting) using their Pro plans, which limits the scale of some analyses. For GPTHuman, we used default settings (tone: College, mode: Balanced). All four AI humanizers were accessed in August 2026.

\begin{figure}[t]
    \centering
    \includegraphics[width=.75\linewidth]{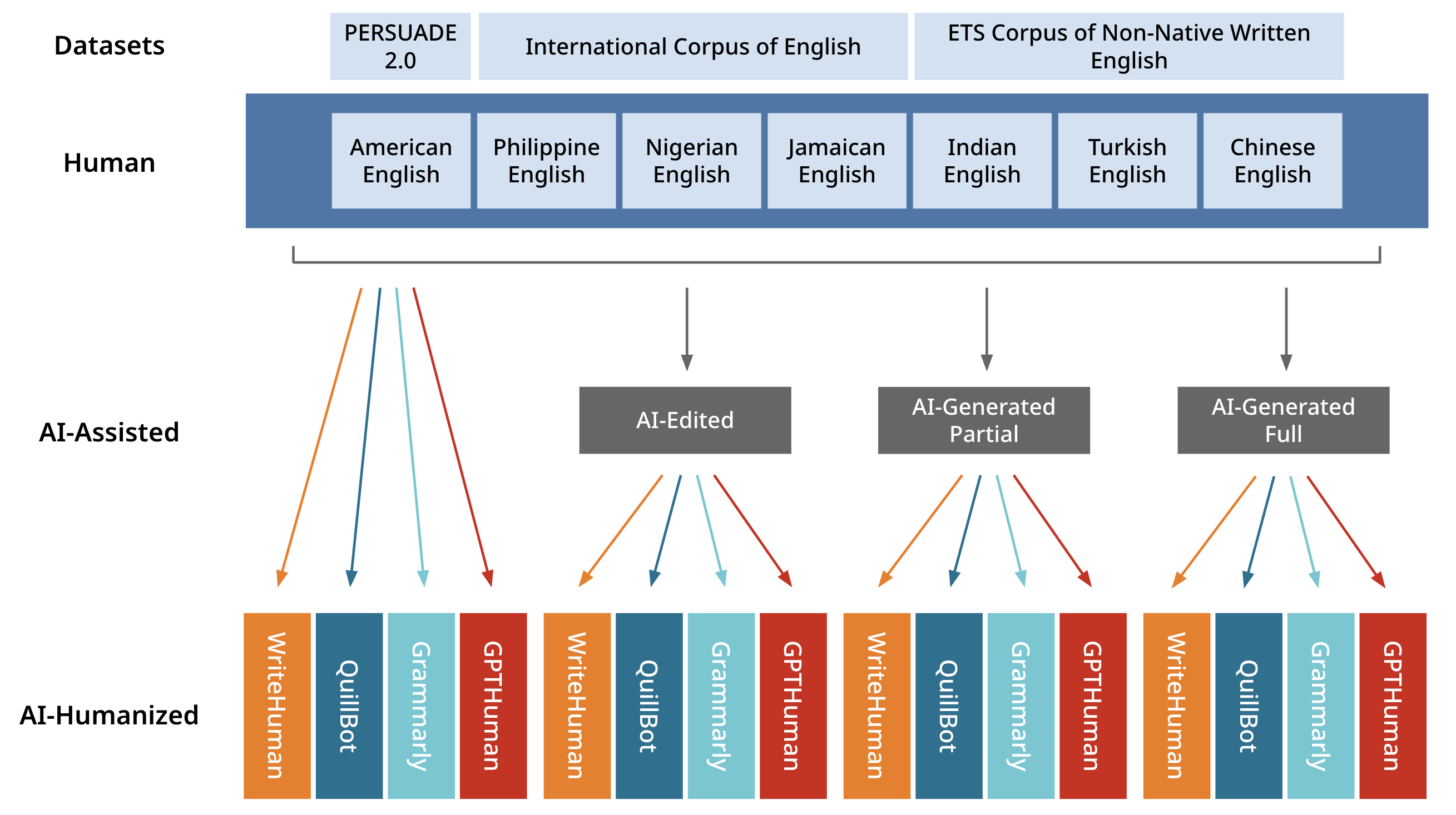}
    \caption{\textbf{Our experimental workflow uses text from seven varieties of English, four levels of AI assistance, and four AI humanizer tools.} Three levels introduce an intermediate AI step: AI-Edited (an LLM edits the human text), AI-Generated Partial (an LLM generates text from an outline derived from the human text), and AI-Generated Full (an LLM generates text from a prompt derived from the human text). We also pass human-written text directly to the AI humanizer. Each text is then processed by all four AI humanizers we study: GPTHuman, Grammarly, Quillbot, and WriteHuman.}
    \label{fig:flowchart}
\end{figure}

\paragraph{Workflows.}
To reflect realistic AI humanizer use cases, we apply AI humanizers to four types of text in increasing order of AI intervention (Table~\ref{tab:workflows}). The first level, Human text, consists of authentic unassisted human writing sourced from the datasets described above. The remaining three levels are AI-assisted: AI-Edited text is produced by prompting an LLM to edit a human-written text; AI-Generated Partial text is produced by first extracting a summary bullet outline from a human text and then generating a new essay from that outline; and AI-Generated Full text is produced by extracting only a one-sentence prompt from the human text and generating a new essay from it. To ensure robustness, three commercially available LLMs (GPT-5.6-Terra, Claude Sonnet 5, and Gemini 3.5 Flash-Lite) are randomly sampled for use across all three AI-assisted text types, and five editing prompts are additionally varied for AI-Edited texts. We show in App. Fig.~\ref{fig:appendix_prompts} that the generated texts do not separate by prompt in an embedding space with the content-independent representations of \citet{wegmann2022}. For each human text, we generate three corresponding AI-assisted texts (Fig.~\ref{fig:flowchart}). The full prompts used for text generation are provided in App. Table~\ref{tab:appendix_prompts}.

\begin{table}[t]
\centering
\small
\caption{We generate four types of text representing increasing levels of AI intervention, from fully human-written to fully AI-generated text. These become inputs for the AI humanizers we study.}
\label{tab:workflows}
\begin{tabularx}{\columnwidth}{@{}lXX@{}}
\toprule
Level of AI Intervention & Method & Rationale \\
\midrule
\textbf{Human} &
Fully human written texts in seven varieties of English, sourced from datasets outlined in Sec.~\ref{sec:3.1}. &
Human writing for comparison against AI-assisted texts. \\
\midrule
\multicolumn{3}{@{}l}{\textit{AI-Assisted Text}} \\
\midrule
\textbf{AI-Edited} (AI-Edit) &
An LLM is prompted to edit human-written texts. To ensure robustness, three commercially available LLMs and five editing prompts are randomly sampled. &
Real-world cases where users write a draft and use LLMs to polish or refine. \\
\textbf{AI-Generated Partial} (AI-GenPartial) &
An LLM is prompted to extract a summary outline and prompt from human text, and the resulting bullet point outline is used to AI-generate a new essay of a specified word count. &
Real-world cases where users provide rough notes or an outline and delegate writing to LLMs. \\
\textbf{AI-Generated Full} (AI-GenFull) &
An LLM is prompted to extract the prompt (e.g., essay prompt) from human text, and the resulting output is used to generate a new essay of a specified word count. &
Real-world cases where users provide only a prompt and delegate writing to LLMs. \\
\bottomrule
\end{tabularx}
\end{table}

\paragraph{Preprocessing.}
Before analyses, all texts were preprocessed to normalize whitespace and remove markdown formatting. All texts were additionally truncated to 350 words (around 2-4 paragraphs) to reduce API costs and mitigate the effect of document length on linguistic diversity metrics.

\subsection{Metrics}
\paragraph{Edit Distance.}
To quantify how much AI humanizer tools alter the surface form of text, we compute edit distance metrics between each AI-humanized text and its source, with AI editing on human text (human text that has been revised by an LLM for improvement rather than humanization) as a baseline. We choose this baseline because AI editing is the practice at the center of current concerns about LLMs homogenizing human expression \cite{padmakumar2024, sourati2025}, so it offers a familiar reference point for a level of modification already considered worrying. AI humanizers are typically applied after AI assistance as an additional step, so comparing against this baseline tests whether AI humanization adds a degree of rewriting comparable to the AI editing that motivates those concerns. Normalized Levenshtein distance \cite{levenshtein1965} measures character-level edit distance between two strings, divided by the length of the longer string. Values range from 0 to 1, with higher values indicating greater difference. To supplement edit distance, we also compute an $n$-gram-based metric, $1 - \text{BLEU-4}$, where BLEU-4 is the sentence-level 4-gram precision score \citep{papineni2002}. We report 95\% confidence intervals for each mean score, estimated with a nonparametric bootstrap that resamples texts with replacement (10,000 resamples) using bias-corrected and accelerated (BCa) intervals \cite{efron1987}.

\paragraph{Linguistic Diversity.}
We measure linguistic diversity across three dimensions following \citet{tevet2021}: lexical and syntactic, which are sub-aspects of form diversity, and semantic, a sub-aspect of content diversity. 95\% confidence intervals were estimated with a nonparametric bootstrap over texts (2,000 resamples) using BCa intervals \cite{efron1987}, recomputed on each resample over distinct-text pairs, excluding a text paired with its own resampled duplicate. For all three metrics, let $N$ denote the number of texts in the set and $t_i$ the $i$-th text.

Lexical diversity is measured using Self-BLEU \cite{zhu2018}, computed as the mean BLEU-4 score of each text against all remaining texts in the set. We report $1 - \text{Self-BLEU}$, so that higher values indicate greater diversity. Let $t_i$ be the hypothesis text, and $\{t_j\}_{j \neq i}$ the set of all remaining texts used as references.
\begin{equation}
\text{Lexical Diversity} = 1 - \frac{1}{N} \sum_{i=1}^{N} \text{BLEU-4}\!\left(t_i \;\Big|\; \{t_j\}_{j \neq i}\right)
\end{equation}

Because Self-BLEU measures $n$-gram overlap, it is partially sensitive to content. However, because each level of AI intervention is derived from the same set of source texts, content is approximately held constant, so differences between levels mostly reflect changes introduced by each transformation.

Syntactic diversity is measured using a graph-based metric \citep{guo2024a, guo2024b}. Dependency trees are generated by a neural parser \citep{qi2020} under the Universal Dependencies framework, with nodes labeled by UPOS tags and edges representing syntactic dependency arcs. Let $G_i$ denote the dependency parse graph of $t_i$ and $\tilde{K}_{\mathrm{WL}}^{(3)}$ the normalized Weisfeiler--Lehman kernel with $k=3$ iterations and a VertexHistogram base kernel \citep{shervashidze2011, siglidis2020}.

\begin{equation}
\text{Syntactic Diversity} = 1 - \frac{1}{N(N-1)} \sum_{\substack{i,j=1 \\ i \neq j}}^{N} \tilde{K}_{\mathrm{WL}}^{(3)}(G_i,\, G_j)
\end{equation}

Semantic diversity is measured using BERTScore \cite{zhang2020}, which computes token-level cosine similarity between contextual embeddings of two texts, producing precision, recall, and F1 scores. Precision measures how well each token in the candidate text is matched by a token in the reference, and recall measures how well each token in the reference is matched by a token in the candidate. F1 is the harmonic mean of precision and recall. We report $1 - \text{BERTScore-F1}$, averaged over all $N(N-1)$ ordered pairs, covering both directions $(t_i, t_j)$ and $(t_j, t_i)$, to produce a symmetric diversity score.

\begin{equation}
\text{Semantic Diversity} = 1 - \frac{1}{N(N-1)} \sum_{\substack{i,j=1 \\ i \neq j}}^{N} \text{BERTScore-F1}(t_i,\, t_j)
\end{equation}

\paragraph{Linguistic Distance.}
We slightly modify these diversity metrics to compute distance between different English varieties. For Lexical Distance, each text is scored against texts from other varieties only as the reference pool, excluding same-variety texts. For Syntactic and Semantic Distance, only cross-variety pairs are included in the mean. We estimated 95\% confidence intervals using a stratified bootstrap with BCa intervals \cite{davison1997, efron1987}, resampling texts within each English variety so that every resample preserved the original number of texts per variety.

\subsection{Distinguishability}

We measure stylistic distinguishability to examine whether AI humanizers introduce distinctive styles of their own, and whether they reduce existing stylistic differences between texts. To capture stylistic changes that may not be anticipated by predefined linguistic features, we use the content-independent style representations proposed by \citet{wegmann2022} and StyleDistance \cite{patel2025}, which are trained to reduce the influence of semantic differences across datasets and use cases.

We train a set of classifiers to measure how distinguishable the styles of different groups of texts are. For all classifiers, each document is represented by its style embedding, on which we train multinomial logistic regressions with fixed regularization ($C=1$). We use 5-fold cross-validation and assign folds to ensure that a classifier is never tested on a document it was trained on or the rewritten versions. We pool predictions from the held-out folds and report accuracy.

First, we assess the distinguishability of texts produced by different AI humanizers by training a classifier on all AI-humanized texts. Because each underlying text appears once per AI humanizer, all four classes share content with the same semantic meaning, and only the rewriting differs. As a baseline point of comparison, we compare the distinguishability of the AI humanizers with the distinguishability of the English varieties in our dataset: Chinese (ETS), Indian (ETS), Turkish English (ETS), Jamaican (ICE), Nigerian (ICE), Philippine English (ICE), and American English, which combines PERSUADE 2.0 and ICE-USA. For comparability, we use the same number of training examples for each classifier, and randomly sample four English varieties at a time so the number of classes are comparable.

Next, we compare the distinguishability of English varieties before and after AI humanization. We train separate seven-way classifiers on human-written texts and on AI-humanized versions of those same texts, using the original English variety labels. The performance difference between these two classifiers represents how much AI humanization removes the distinguishability of the seven English varieties.

\section{Results}
We first examine the marketing claims made by AI humanizer companies (Sec.~\ref{sec:4.1}). We then study these systems in practice, investigating how much they modify human-written text (Sec.~\ref{sec:4.2}), whether each AI humanizer imposes a distinct style (Sec.~\ref{sec:4.3}), and whether AI humanizers homogenize text in similarly concerning ways to LLMs for editing (Sec.~\ref{sec:4.4}). Our findings suggest that rather than preserving characteristics of human writing, each AI humanizer imposes a distinctive and relatively homogeneous style on rewritten text.

\subsection{AI humanizers are marketed as making text more human-like, not as evading AI detectors.}
\label{sec:4.1}
First, we analyze the marketing claims that AI humanizer companies make, as well as the methodological changes they describe the AI humanizers as implementing. Table~\ref{tab:claims} presents a sample of these claims across the four commercial AI humanizers we study (see App. Table~\ref{tab:appendix_claims} for these claims across the eight other candidate AI humanizers). Across all tools, the marketing claims describe AI humanizer effects as naturalness, authenticity, and the preservation of the user's voice. The claims differ slightly in emphasis, with some suggesting that AI humanization moves text toward some general standard of human expression and others suggesting that it preserves the distinctive characteristics of a writer. 

To achieve these effects, the websites describe transformations such as altering word choice, rephrasing sentences, and removing flagged patterns, applied uniformly independent of the author. Some additionally claim to alter tone, cadence, and ``template phrasing.'' Notably, one of WriteHuman's marketing claims is that it shifts sentence structure ``toward the variation human writers naturally bring to a page,'' yet its methodology claims reveal that it targets patterns identified in its own 2026 study of AI writing tells, which analyzed drafts produced by GPT, Claude, Gemini, Grok, and other major models. In other words, ``human'' writing is defined not by reference to human text, but by the absence of features associated with AI-generated text.

\begin{table}[t]
\centering
\small
\caption{\textbf{Claims about human writing and methodology found in AI humanizer websites.} All four AI humanizers market themselves as producing natural, human-sounding writing, with varied claims about their underlying methods. See App. Table~\ref{tab:appendix_claims} for these claims across all twelve candidate AI humanizers.}
\label{tab:claims}
\begin{tabularx}{\columnwidth}{@{}lXX@{}}
\toprule
AI Humanizer & Marketing Claims & Methodology Claims \\
\midrule
GPTHuman &
``GPTHuman writes like you actually think --- natural, and 100\% human'' & Restructures sentence rhythm and diversifies word choice \\
Grammarly &
``Make AI writing sound unmistakably like you'' & Rephrases sentences and adjusts wording and tone \\
Quillbot &
``Good writing sounds like a person''; ``Write naturally, write responsibly'' & Alters word choice and refines sentence structure (see App. Tables~\ref{tab:quillbot_mechanisms} and \ref{tab:quillbot_signals} for claims made in the AI humanizer interface) \\
WriteHuman &
``Elevate AI to human perfection''; ``Authentically Human''; ``Your Voice, Preserved''; ``The cadence, word choice, and sentence structure shift toward the variation human writers naturally bring to a page, while your original meaning stays intact.'' & Targets patterns from their 2026 study of AI writing tells, where they analyzed thousands of drafts produced by GPT, Claude, Gemini, Grok, and other major models; removes template phrasing (e.g., ``it is important to note'' and ``in today's fast-paced world''), predictable cadence, uniform sentence length, and mechanical transitions (e.g., ``furthermore'' and ``moreover'')\\
\bottomrule
\end{tabularx}
\end{table}

While AI humanizers are commonly understood as tools for evading AI detectors \cite{lebrun2024, masrour2025}, their marketing largely avoids this framing. On their homepages, WriteHuman makes twelve claims about humanness and only one about evading AI detectors, and GPTHuman makes eleven and two (App. Table~\ref{tab:marketing_claims}). Grammarly and Quillbot go further, explicitly disavowing detector evasion; Quillbot, for instance, states that its humanizer ``isn't a tool for evading AI detection.'' However, this framing is not consistent across the companies' broader materials. GPTHuman and WriteHuman continue to promote detector evasion in blog posts and paid advertisements (e.g., a GPTHuman blog section titled ``Best AI Humanizer to Bypass Turnitin''). In August 2026, GPTHuman's website also claimed a 99.9\% success rate against leading AI detectors; by December 2026, it instead offered to protect users from AI detector ``false positives,'' implying that their text is already human-written. The emphasis on humanness may therefore reflect a shift in positioning rather than in function. Regardless, this public framing shifts the stated motivation from evading detection to a general aversion to text that ``sounds'' AI-generated, raising the question of whose writing already sounds that way, and who bears the cost when it is rewritten. We next empirically examine the effects of these AI humanizers, beginning with how they behave when the input is text that is already human-written.

\subsection{AI humanizers heavily modify human-written text.}
\label{sec:4.2}

\begin{figure}[t]
    \centering
    \includegraphics[width=1\linewidth]{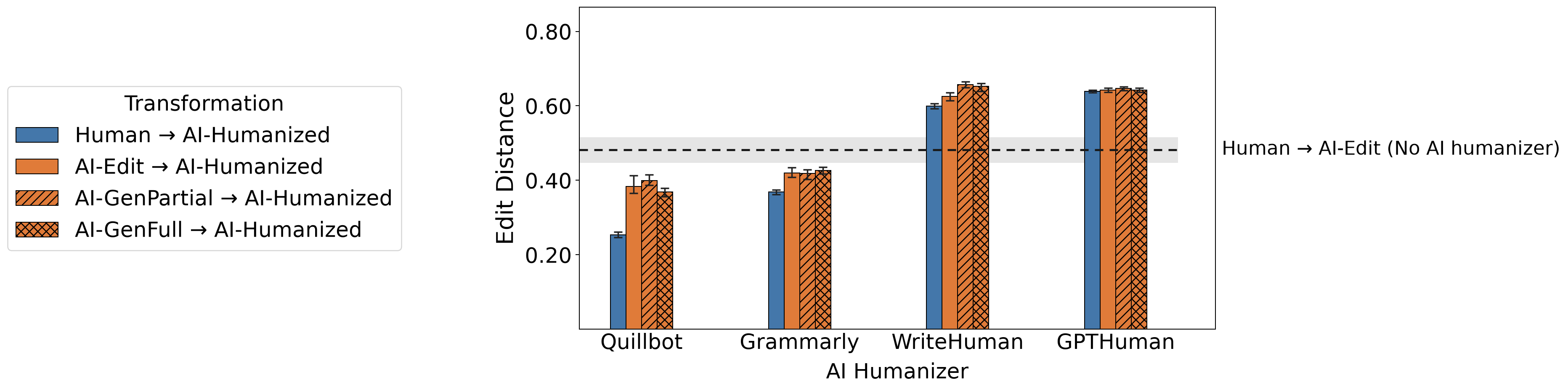}
    \caption{\textbf{Levenshtein distance between input and AI-humanized texts across four AI humanizers and four levels of AI intervention.} The dashed line marks the edit distance between human-written and AI-edited text without humanization, serving as a reference and magnitude of transformation introduced by an LLM alone. Higher values indicate greater character-level modification, and we see that AI humanizers edit already-human text a lot, and to almost the same degree as AI-assisted text. Error bars show 95\% bootstrap confidence intervals.}
    \label{fig:edit-distance}
\end{figure}

If AI humanizers were to be good at removing ``AI writing features'' and adding in ``human writing features,'' we would expect that the amount of transformation should differ depending on the amount of AI assistance in the input text. Fig.~\ref{fig:edit-distance} compares the Levenshtein distance across four levels of AI intervention and four AI humanizers. All AI humanizers substantially transform human-written text: the minimum edit distance of 0.26 indicates character-level changes for 26\% of the longer text's length, and two AI humanizers, WriteHuman and GPTHuman, transform text written by humans even more extensively than AI editing does. Results are consistent under a different metric based on $n$-grams, $1 - \text{BLEU-4}$ (App. Fig.~\ref{fig:appendix_editdistance}). Notably, AI humanizers transform human text to nearly the same extent as AI-assisted text, suggesting that these tools apply edits regardless of the text's origin. This is particularly ironic given that they even make text written by humans more ``human-like.'' 

\subsection{Each AI humanizer has a distinctive style, rather than converging on a ``human'' style.}
\label{sec:4.3}

We next investigate how AI humanizers transform style characteristics across different levels of AI intervention. We use style embeddings from \citet{wegmann2022} and use cosine similarity, finding that AI-humanized texts are more stylistically similar to different texts transformed by the same AI humanizer than to the same text transformed by other AI humanizers. This occurs in 65.2\% of comparisons across all AI-humanized texts, indicating that the style introduced by AI humanizers outweighs the style characteristics of the original text. To gauge how strong the styles imposed by AI humanizers are, we compare how well classifiers can distinguish which AI humanizer rewrote a text with how well they can distinguish which English variety a human-written text comes from. Logistic regression classifiers trained and tested on style embeddings of \citet{wegmann2022} distinguish between four English varieties with 67.9\% accuracy and four AI humanizers with 62.0\% accuracy; the accuracies are 75.9\% and 67.5\% respectively on StyleDistance embeddings \cite{patel2025} (for reference, accuracy of a random classifier would be 25\%). The styles that AI humanizers impose are almost as distinguishable as English varieties.

To better understand these stylistic trends of AI humanizers, we look at a more interpretable feature of lexical markers that are distinctive to each AI humanizer. We compute the log odds of the distinctive words disproportionately associated with each AI humanizer (App. Table~\ref{tab:logodds_tools}). These words reveal consistent differences in vocabulary across tools. Texts AI humanized by GPTHuman notably favor the word \textit{put} and inflections such as \textit{putting} and \textit{puts}. Grammarly introduces formal discourse connectives \textit{moreover}, \textit{nevertheless}, \textit{therefore}, and \textit{thus}, characteristic of essay-style writing, and notably favors the British spelling \textit{travelling}. Quillbot, alongside informal term \textit{nite} and the Americanism \textit{everyplace}, introduces \textit{advertize}, an archaic American spelling of \textit{advertise}; \textit{busses}, an archaic spelling of \textit{buses}; and the ambiguous \textit{vise}, suggesting the tool may introduce spelling variants absent from the other AI humanizers. Table~\ref{tab:quillbot_spelling} provides examples of these words in text AI humanized by Quillbot. 

\begin{table}[t]
\centering
\small
\caption{Recurring non-standard spellings introduced by Quillbot, with examples from the corpus.}
\label{tab:quillbot_spelling}
\begin{tabularx}{\columnwidth}{@{}lXX@{}}
\toprule
Word & Before AI Humanization & After AI Humanization \\
\midrule
\textit{nite} & ``often not returning home until nine or ten at \textbf{night}'' 
  & ``often not getting home until nine or ten at \textbf{nite}'' \\
  \cline{2-3}
  & ``benefit from a kind of group synergy --- throwing parties that last late into the \textbf{night}'' & ``enjoy throwing parties late into the \textbf{nite}'' \\
\midrule
\textit{vise} & ``elect the President and \textbf{Vice} President of the United States'' 
  & ``elect the President and \textbf{Vise} President of the United States'' \\
  \cline{2-3}
  & ``people think \textbf{vice} versa'' & ``people think \textbf{vise} versa'' \\
\midrule
\textit{everyplace} & ``are \textbf{prevalent} in our society'' 
  & ``are \textbf{everyplace} in our society'' \\
  \cline{2-3}
  & ``you can see cars \textbf{everywhere}'' & ``you can see cars \textbf{everyplace}'' \\
\midrule
\textit{advertize} & ``that is why companies create \textbf{advertisements}'' 
  & ``the main reason why companies \textbf{advertize}'' \\
  \cline{2-3}
  & ``they cannot survive in the market if they \textbf{advertise} a product falsely'' & ``if they \textbf{advertize} a product wrong, they cannot survive in the market'' \\
\midrule
\textit{busses} & ``without being tied to rigid \textbf{bus} or train schedules'' 
  & ``without having to stick to the rigid schedules of \textbf{busses} or trains'' \\
  \cline{2-3}
  & ``build high-speed trains, electric \textbf{buses}, and other environmentally friendly transport networks'' & ``build high-speed trains, electric \textbf{busses} and other eco-friendly transport networks'' \\
\bottomrule
\end{tabularx}
\end{table}

Manual analysis further reveals that AI humanizers replace a diverse set of paragraph openers with a consistent phrase. To identify this pattern, we manually read the opening words of sentences in AI-humanized essays and observed a consistency in phrasing across texts. We then traced back to the source texts to confirm that this uniformity was not present in the inputs, ruling out the possibility that the repetition was inherited from the input, and thus attributing it to the AI humanizer itself. Table~\ref{tab:qual} presents a sample of these patterns for each AI humanizer. GPTHuman converts varied expressions of stance into a ``There is no [doubt/denying/shortage]'' construction, Grammarly replaces diverse transitions such as ``what's more,'' ``also,'' and ``in addition'' with ``Moreover,'' Quillbot rewrites ``however,'' ``yet,'' and ``finally'' as ``But,'' and WriteHuman opens opinion statements with ``Personally.''

\begin{table}[t]
\centering
\small
\caption{\textbf{Stylistic fingerprints of four AI humanization tools, illustrated with sentence openers before and after AI humanization.} Each AI humanizer tool produces stylistically consistent transformations, particularly in opening sentence constructions.}
\label{tab:qual}
\begin{tabularx}{\columnwidth}{@{}lXX@{}}
\toprule
AI Humanizer & Before AI Humanization & After AI Humanization \\
\midrule
\multirow{3}{*}{GPTHuman} & ``\textbf{I definitely agree} that successful people are more willing to try new things and take more risks rather than only doing what they already know how to do well.'' & ``\textbf{There is no doubt} in my mind that one of the hallmarks of a successful person is a readiness to put themselves out there and take on risks.'' \\
\cline{2-3}
 & ``\textbf{Of course,} the car is a kind of very important transfer tools.'' & ``\textbf{There is no denying} the car is an indispensable means of transport.'' \\
 \cline{2-3}
 & ``\textbf{this is a conversial issue} about it is better that learn different aspects than to specialize in one specific subject.'' & ``\textbf{There is no shortage} of debate as to whether one is better served by acquiring a range of skills or by honing in on a single discipline.'' \\
\midrule
\multirow{3}{*}{Grammarly} & ``\textbf{what's more,} trying things and taking risks can make you realise and know more about the society.'' & ``\textbf{Moreover,} trying new things and taking risks enables you to become more aware of and to know more about society.'' \\
\cline{2-3}
 & ``\textbf{Also,} the more and more city planners realize this problem.'' & ``\textbf{Moreover,} an increasing number of city planners have come to realise this problem.'' \\
 \cline{2-3}
 & ``\textbf{In addition,} insufficient regulation and oversight of advertisements can easily lead to the appearance of false advertisements.'' & ``\textbf{Moreover,} because there is inadequate regulation and supervision of advertisements, false advertisements can easily appear.'' \\
\midrule
\multirow{3}{*}{Quillbot} & ``\textbf{However,} this period is also fraught with anxiety.'' & ``\textbf{But} this period is also fraught with anxiety.'' \\
\cline{2-3}
 & ``\textbf{Yet,} some students just mermorize the formulas and they do not really understand why this formula comes out.'' & ``\textbf{But} some students just memorize the formulas and they do not really understand why this formula comes out.'' \\
 \cline{2-3}
 & ``\textbf{Finally,} if they can sell stuff that way why do they collect and replace their faulty product.'' & ``\textbf{But} if they can sell stuff that way, why do they collect and replace their defective product?'' \\
\midrule
\multirow{3}{*}{WriteHuman} & ``\textbf{I believe} that successful people will only do what they are already skilled.'' & ``\textbf{Personally,} I think successful people only do what they are good at because they know that no one can take the spot they are best at.'' \\
\cline{2-3}
 & ``\textbf{In my opinion,} I dissagree this idea.'' & ``\textbf{Personally,} I'm against it.'' \\
 \cline{2-3}
 & ``\textbf{However,} the most possible case if for both scenery and relax.'' & ``\textbf{Personally,} I find that traveling for both sightseeing and relaxation is the most common.'' \\
\bottomrule
\end{tabularx}
\end{table}

\subsection{AI humanizers diminish linguistic distinctions without restoring diversity.}
\label{sec:4.4}

\begin{figure}[t]
    \centering
    \includegraphics[width=1\linewidth]{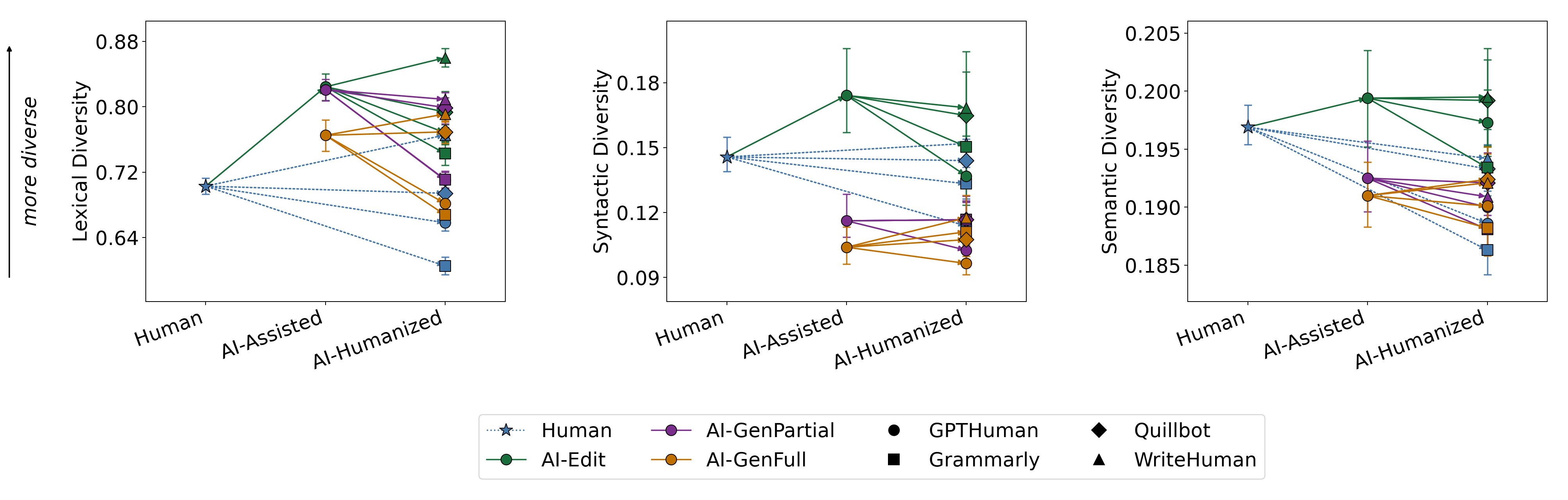}
    \caption{\textbf{Lexical, syntactic, and semantic diversity across three writing stages.} GPTHuman and Grammarly generally decrease diversity, while the effects of Quillbot and WriteHuman are more variable. Lines trace each source from Human text through AI-Assisted (e.g., fully AI-generated, AI-edited) to AI-Humanized output; downward movement indicates decreasing diversity.}
    \label{fig:workflows}
\end{figure}

Having established that AI humanizers generate text with distinctive styles, we now examine whether these transformations narrow the diversity of outputs relative to their inputs. One common concern about AI writing assistance is that it leads to a monoculture of language and thoughts~\cite{padmakumar2024}. If individuals use AI humanizers in response to backlash against AI writing, we should be especially concerned if these tools further homogenize the writing. To analyze this, we first examine changes in linguistic (i.e., lexical, syntactic, semantic) diversity from human to AI-assisted to AI-humanized texts (Fig.~\ref{fig:workflows}). The effect of AI humanization on lexical diversity is mixed: some AI humanizers (GPTHuman and Grammarly) reduce it substantially, while others (Quillbot and WriteHuman) produce negligible effects. Syntactic diversity is sharply reduced by AI assistance, and AI humanization does little to recover it. Semantic diversity shows a similar pattern. Rather than seeing clean homogenization across all metrics and AI humanizers, we instead find that AI humanization fails to restore linguistic diversity to the levels of human text before AI assistance. We also unexpectedly see that editing by an LLM increases diversity. This may be because the dataset we used contained text coming from a constrained set of prompts, or that the variation of LLMs and prompts we used increased diversity in the pooled set; we leave further investigation to future work.

Overall, we focus on the signal that AI humanizers contribute to the homogenization of actual human writing.

\begin{figure}[t]
    \centering
    \begin{subfigure}[b]{0.5\textwidth}
        \centering
        \includegraphics[width=\textwidth]{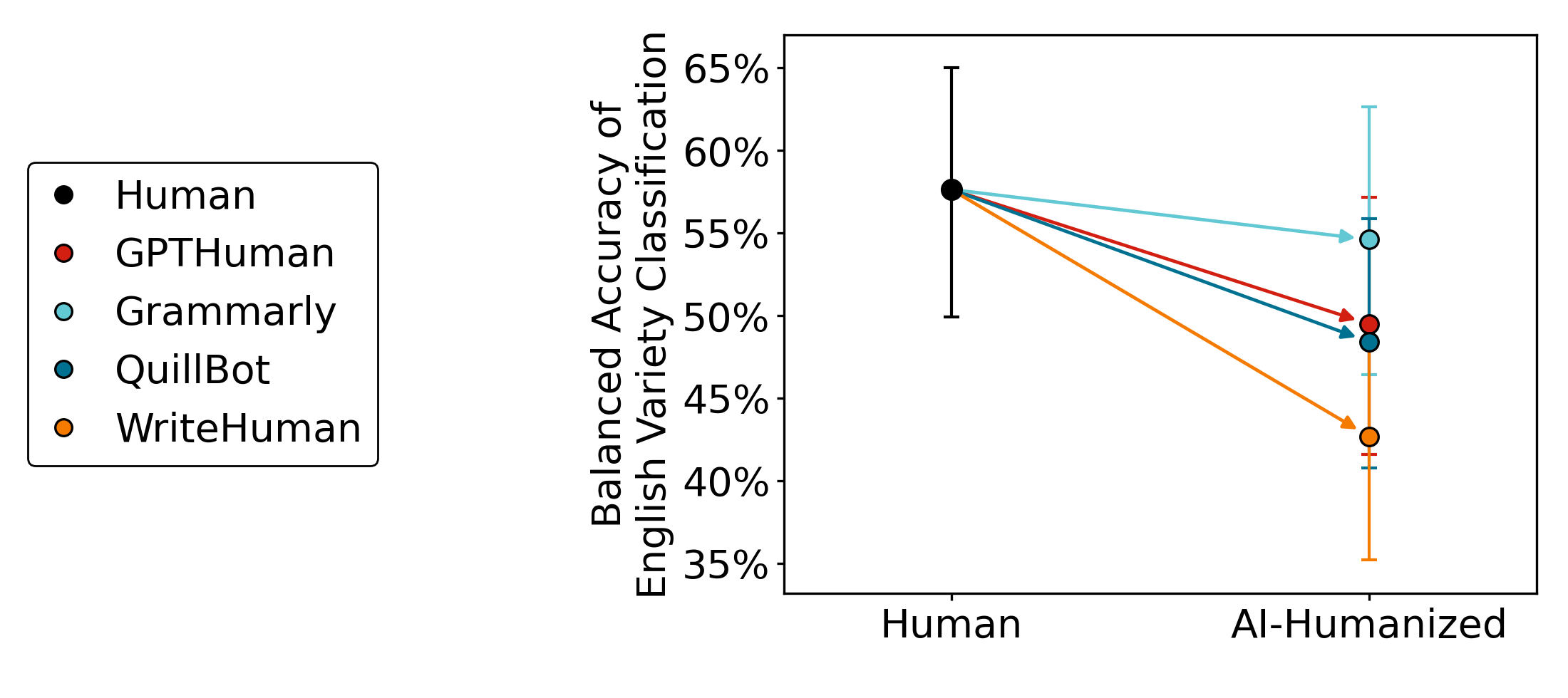}
        \caption{}
        \label{fig:4.4a}
    \end{subfigure}
    \hfill
    \begin{subfigure}[b]{1\textwidth}
        \centering
        \includegraphics[width=\textwidth]{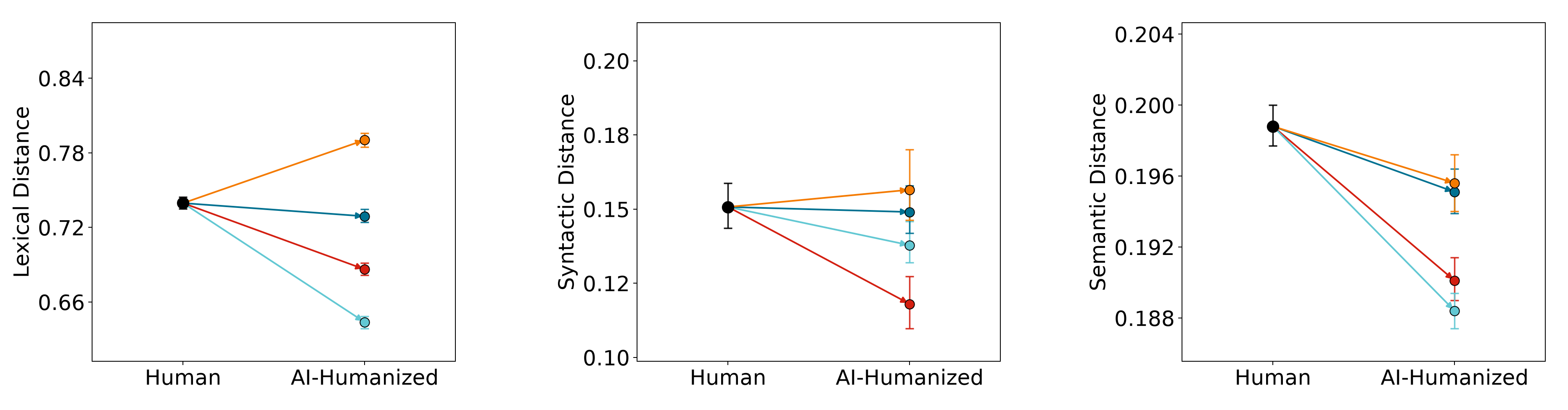}
        \caption{}
        \label{fig:4.4b}
    \end{subfigure}
    \caption{English variety classifier accuracy and linguistic distance between English varieties before and after AI humanization. (a) \textbf{Balanced accuracy of a seven-way English variety classifier.} AI humanization reduces English variety distinguishability, with WriteHuman showing the largest drop in balanced classification accuracy. (b) \textbf{Lexical, syntactic, and semantic distances between English variety pairs.} Higher distance indicates greater across-variety distance.}
    \label{fig:4.4}
\end{figure}

Beyond general concerns of homogeneity and a reduction in diversity, we are specifically interested in whether AI humanizers preserve the linguistic differences between English varieties in human text. This is an especially important dimension of diversity because AI humanizers trained on some English varieties may disproportionately alter or erase features of others. We train two logistic regression classifiers to classify English variety on original human writing and AI-humanized versions of the same text (Fig.~\ref{fig:4.4a}), finding that English variety classification accuracy falls from an average of 59.9\% on human text to 51.4\% after AI humanization. This drop is clear among ICE varieties and smaller among ETS varieties, as shown in App. Table~\ref{tab:variety-drop}. Further, we see in Fig.~\ref{fig:4.4b} that AI humanization with three out of four AI humanizers reduces the distance between texts of different English varieties based on lexical, syntactic, and semantic features. However, this loss of distinguishability does not necessarily correspond to a reduction in overall linguistic diversity. This is especially evident in the case of WriteHuman, which generally does not decrease linguistic diversity but shows the greatest drop in English variety distinguishability. Given the mixed changes to linguistic diversity that we previously saw in Fig.~\ref{fig:workflows}, we interpret that AI humanizers can maintain or even increase aggregate linguistic diversity while diminishing the differences between different varieties of English.

\section{Discussion}

AI humanizers make grand promises to make writing more ``natural,'' authentically ``human,'' and reflective of the author's voice. However, despite their website's explicit marketing claims, a wider look at their broader advertising, including blog posts and sponsored influencer videos~\cite{giray2026}, reveals their another key purpose is to prevent text from being flagged by AI detectors. These goals of ``humanizing'' text and evading AI detectors are not always compatible --- evading AI detectors, which may themselves enforce a questionable boundary of what counts as ``human-written,'' may require AI humanizers to push writing toward a narrow distribution of linguistic features that AI detectors are less likely to flag. Text with this distribution would then be more likely to enter the world as ostensibly human writing and may influence how human writing is perceived or understood going forward.

Our findings also reveal inconsistencies between AI humanizers' marketing claims and the ways that AI humanizers actually transform text. First, rather than maintaining the authorial voices of users, they substantially edit input text and modify the style regardless of whether it was written by humans or generated by AI. Second, despite sharing an objective of making text more ``human,'' each AI humanizer introduces its own distinct style into text. Third, rather than making AI-assisted texts reflect the range of human expression, AI humanizers fail to recover original levels of linguistic diversity and reduce linguistic distinctions between English varieties. Together, these findings reveal tensions in the behaviors of AI humanizers and raise broader questions about the role of AI tools in constructing norms of human expression, mediating authorship, and maintaining linguistic difference.

\paragraph{Authorship as practice vs. property.} Our findings challenge the premise underlying AI humanizers that human authorship is just a characteristic of text. AI humanization substantially transforms human text, sometimes to a greater extent than AI editing does, and introduces distinctive styles across text created through all levels of AI intervention. The linguistic attributes of a text can be manipulated independently of its ideation and articulation. However, authorship has long been recognized as an iterative practice of developing, expressing, and revising ideas~\cite{FlowerCognitive1981}. We draw on cyborg theory's rejection of a clear, natural boundary between humans and technology \cite{haraway1991cyborg}. Instead, we understand authorship as already mediated by technology, which challenges the premise of AI humanizers and AI detectors that AI and human writing are identifiably distinct. Treating authorship as no more than a set of textual characteristics overlooks the intellectual and expressive dimensions of this labor. More critically, this makes recognition of authorship contingent on whether text looks like some predefined notion of human writing. When these surface expectations are not met, individuals may face material consequences for how their work is evaluated in educational and professional settings~\cite{kadoma2025}. As AI increasingly mediates writing, writers may face an additional burden of making their authorship recognizable, one that may fall disproportionately on writers whose linguistic practices differ from prevailing expectations of human writing.

Our findings also show that this notion of human writing is constructed. Because AI humanizers operationalize ``human-likeness'' through the ability to evade AI detectors, their styles reflect the linguistic characteristics of the boundary that AI detectors enforce between AI and human writing rather than how humans actually write. We caution against the positioning of certain linguistic attributes as human-like, because that necessarily positions others as less human-like. This concern moves beyond AI humanizers to any AI system that treats subjective categories as objective properties that can be reproduced or optimized for. Recent work makes a parallel argument about AI ``slop,'' framing it as a community's social judgment rather than an intrinsic property of text~\cite{so2026}. We must not use AI systems to participate in determining what kinds of human expression are seen as legitimate.

\paragraph{Linguistic diversity vs. difference.} Finally, our findings also complicate what it means to maintain the diversity of human expression. In our results, AI humanizers often maintain aggregate linguistic diversity, even as some varieties become less distinguishable from each other. As such, overall linguistic diversity as captured by common metrics can miss socially important forms of diversity and is insufficient on its own to characterize how linguistic changes affect different groups \cite{zhao2024}. Different English varieties reflect not only linguistic variation but also community membership and social identity, which makes their preservation culturally important~\cite{BucholtzIdentity2005, eckert2012three, kachru1985}. As AI increasingly mediates human expression \cite{hancock2020}, preserving the range of human expression requires attending to both the aggregate linguistic diversity and subgroup disparities.

\section{Conclusion}

We conclude by emphasizing that AI humanizers do not simply add inherent characteristics of ``human writing'' but rather rewrite text to impose tool-specific linguistic conventions. Even when AI humanizers maintain aggregate linguistic diversity, they reduce differences between English varieties, suggesting that common diversity metrics can miss socially impactful forms of homogenization. We argue that as AI humanizers construct particular standards of ``human'' writing, they also specify which are considered legitimate. This involves drawing boundaries between writing that conforms to these standards as ``human'' and writing that does not as inhuman. Thus, as AI writing tools increasingly influence human writing, it is important to consider whose writing they entrench as recognizably human.

\section*{Acknowledgments}
Many thanks to Kevin Ren, Haley Lepp, and Eve Fleisig for their feedback. We acknowledge support from Coefficient Giving, Survival and Flourishing Fund, Schmidt Science's AI2050 program, and LinkedIn. This work was completed as part of VY's participation in Cornell Bowers Undergraduate Research Experience summer program. VR is supported by the National Science Foundation Graduate Research Fellowship Program under Grant No. DGE-2139899. Any opinions, findings, and conclusions or recommendations expressed in this material are those of the authors and do not necessarily reflect the views of the National Science Foundation.

\section*{Generative AI Usage Statement}
In this work, we used models from Anthropic's Claude Sonnet and Opus series for code development (writing and debugging) and LaTeX formatting.

\section*{Ethical Considerations Statement}

This study relies on existing corpora containing student essays and other human-authored texts rather than recruited participants, minimizing direct human subjects concerns. However, submitting text to AI humanizer tools raises questions about unintended model training on that data. Further, the seven English varieties are represented through particular datasets and use cases, which cannot capture the full diversity within each variety. More broadly, identifying linguistic features that mark writing as ``human'' risks implying that authorship can be inferred from textual characteristics. Finally, there is an inherent tension between linguistic preservation and individual agency, given that AI humanizers may provide genuine benefits to some writers.

\bibliographystyle{ACM-Reference-Format}
\bibliography{citations.bib}

\appendix
\section{Supplementary Information}
\label{sec:a}

\begin{table}[H]
\centering
\small
\caption{AI humanizer candidates.}
\label{tab:appendix_humanizers}
\begin{tabularx}{\columnwidth}{@{}llXXl@{}}
\toprule
AI humanizer & Claimed users & Web pricing & API pricing & API available\\
\midrule
Undetectable AI & 20M+ & 10K words = \$9.99/mo; 20K words = \$19/mo; 35K words = \$31/mo & \$49/mo; \$0.20 / 1K words; 245,000 words included & \checkmark \\
GPTHuman     & 1M+ & 25K words = \$15/mo; 60K words = \$25/mo; Unlimited = \$49/mo & 100K credits = \$35; 500K = \$100; 1M = \$150; 2M = \$270; 5M = \$500; 20M = \$900 (credits do not expire) & \checkmark \\
StealthWriter   & --- & 250K words/day = \$20/mo; 750K words/day = \$50/mo & --- & $\times$ \\
StealthGPT      & --- & \$19.99/mo (Basic); \$39.99/mo (Pro) & \$2/1K words & \checkmark \\
WriteHuman      & 5M+ & 240K words = \$18/mo; Unlimited = \$36/mo & 125K words = \$29/mo; 1M words = \$69/mo & \checkmark \\
Humanize AI     & 6M+ & 10K words = \$14.99/mo; 50K words $\approx$\$21/mo; 200K words $\approx$\$35/mo & Not published & \checkmark \\
BypassGPT       & --- & 5K words = \$12/mo; 30K words = \$35/mo; Unlimited = \$39/mo & 50K words = \$49/mo; 200K words = \$119/mo; 1M words = \$419/mo & \checkmark \\
Quillbot        & 70M; 25M MAU & \$19.95/mo (Unlimited paraphrasing) & --- & $\times$ \\
Grammarly       & 40M+ DAU & Pro \$12/mo & --- & $\times$ \\
Walter Writes AI& --- & \$8/mo (Starter, 30K words); \$13/mo (Pro, 70K words) & 300K words = \$49/mo; 1M words = \$129/mo & \checkmark \\
Phrasly         & --- & $\approx$\$10.99/mo (annual); $\approx$\$19.99/mo (monthly) & 700K words = \$100/mo & \checkmark \\
HumanizerPRO    & --- & \$19/mo (1M words) & 250K words = \$79/mo; 500K words = \$149/mo & \checkmark \\
\bottomrule
\end{tabularx}
\end{table}

\begin{table}[H]
\centering
\small
\caption{Prompts used to generate AI-edited and AI-generated texts.}
\label{tab:appendix_prompts}
\begin{tabularx}{\columnwidth}{@{}lX@{}}
\toprule
AI-Assisted Text & Prompts \\
\midrule
\multirow{5}{*}{\textbf{AI-Edited} (AI-Edit)} & Edit this text \\ & Improve this writing \\ & Make this sound better overall \\ & Fix this but keep the same meaning \\ & Rewrite this so it sounds good
 \\
 \midrule
\multirow{4}{*}{\textbf{AI-Generated Partial} (AI-GenPartial)} & 1. Read the essay below and back out (1) in one-sentence what the school assignment prompt for it could have been and (2) a concise set of summary bullet points covering the essay's most important ideas. Do not write the essay itself. \\ & 2. Using the prompt and summary bullet points below, write an essay of no more than 350 words that answers the prompt. \\ 
 \cline{2-2}
 & 1. Read the business letter below and back out (1) in one sentence what situation, request, or incoming correspondence this letter could have been written in response to, and (2) a concise set of summary bullet points covering the letter's most important points. Do not write the letter itself.
\\ & 2. Using the situation and summary bullet points below, write a business letter of no more than 350 words that responds to it.
 \\
 \midrule
\multirow{4}{*}{\textbf{AI-Generated Full} (AI-GenFull)} & 1. Read the essay below and back out in one-sentence what the school assignment prompt for it could have been. Do not write the essay itself.
 \\ & 2. Using the prompt below, write an essay of no more than 350 words that answers the prompt.
\\ 
 \cline{2-2}
& 1. Read the business letter below and back out in one sentence what situation, request, or incoming correspondence this letter could have been written in response to. Do not write the letter itself.
\\ & 2. Using the situation below, write a business letter of no more than 350 words that responds to it.
 \\
\bottomrule
\end{tabularx}
\end{table}

\begin{figure}[H]
    \centering
    \includegraphics[width=.7\linewidth]{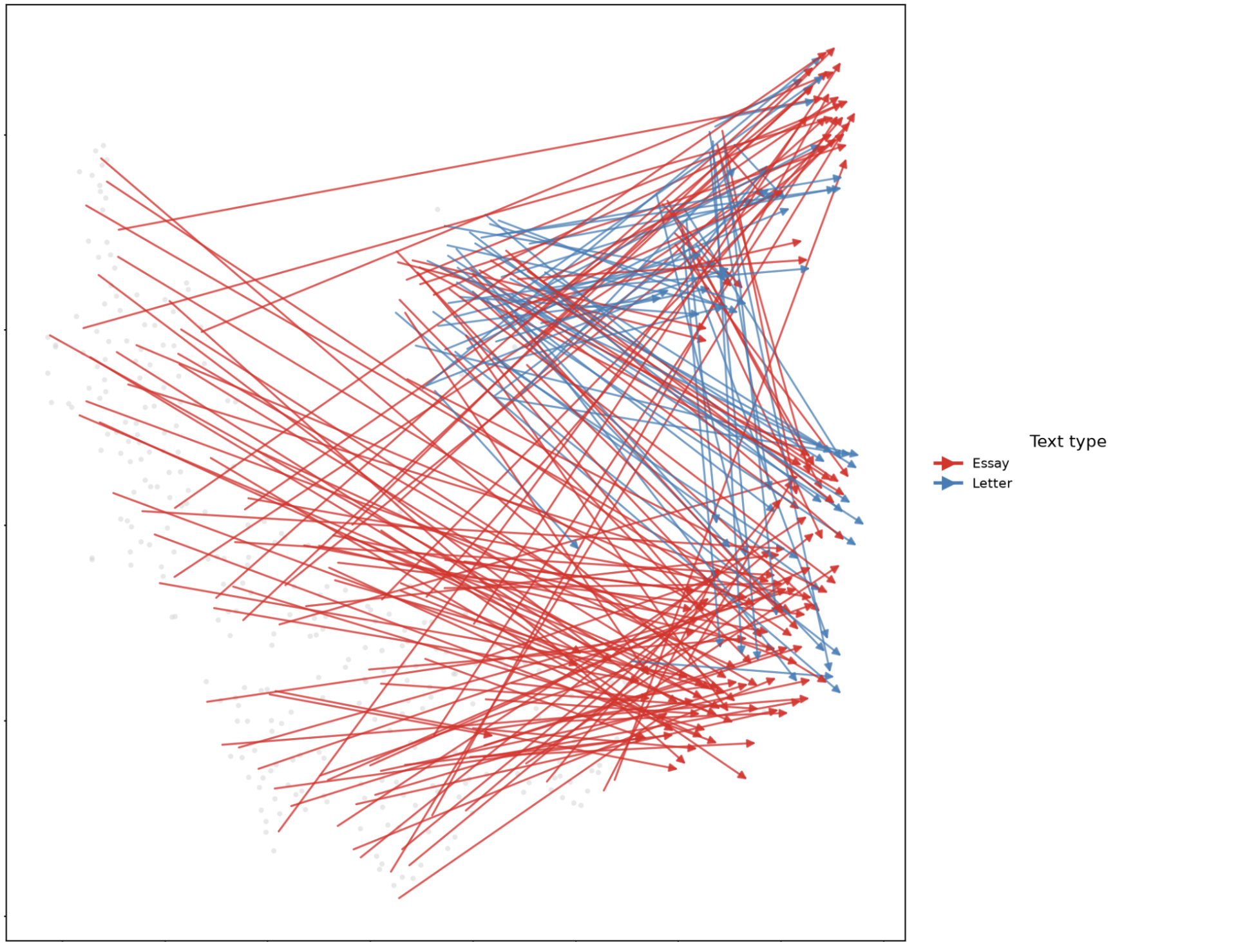}
    \caption{\textbf{t-SNE projection of Human to AI-Edit transform in embedding space with embeddings of \citet{wegmann2022}.} AI-Edited texts do not separate by text domain (e.g., student essay or business letter).}
    \label{fig:appendix_domains}
\end{figure}

\begin{figure}[H]
    \centering
    \includegraphics[width=.7\linewidth]{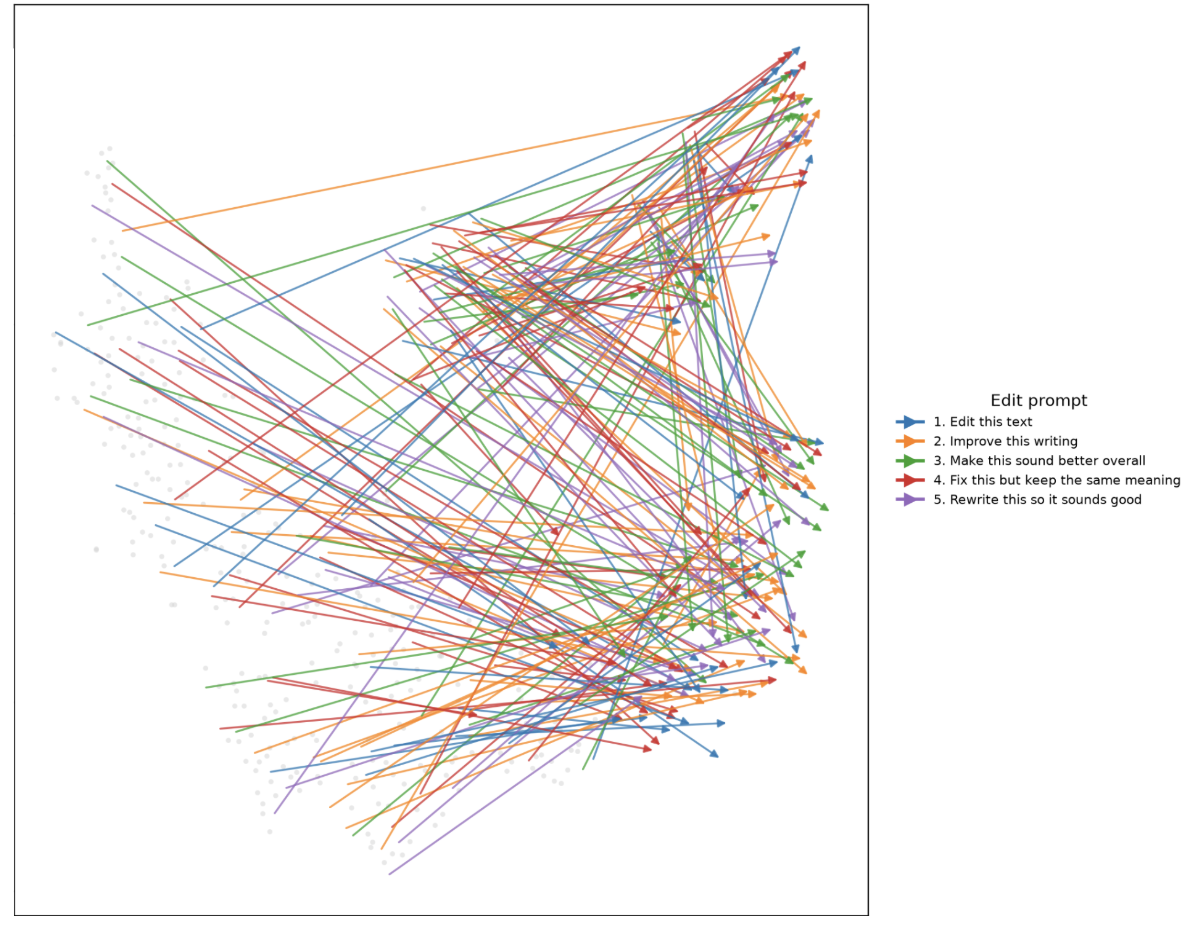}
    \caption{\textbf{t-SNE projection of Human to AI-Edit transform in embedding space with embeddings from \citet{wegmann2022}.} Human and AI-Edited texts do not separate by edit prompt.}
    \label{fig:appendix_prompts}
\end{figure}

\section{Additional Results}
\label{sec:b}

\begin{table}[H]
\centering
\small
\caption{\textbf{Eight candidate AI humanizers that were not selected share similar marketing language emphasizing naturalness and human-sounding output.} Claims about human writing and methodology found in candidate AI humanizer marketing materials.}
\label{tab:appendix_claims}
\begin{tabularx}{\columnwidth}{@{}lXX@{}}
\toprule
AI Humanizer & Marketing Claims & Methodology Claims \\
\midrule
Undetectable AI &
``Give your writing a human voice'' & Identifying which parts are likely to be flagged and rewrites those sections by varying sentence structure, enriching vocabulary, and adjusting tone \\
StealthWriter &
``Naturally human, polished, and ready to use'' & --- \\
StealthGPT &
``StealthGPT's AI humanizer converts AI to human text instantly'' & ``It's trained on billions of human-written sentences to understand what authentic human writing looks like across sentence structure, vocabulary distribution, rhythm, and transitional patterns. When it processes your text, it doesn't just swap words. It rewrites the passage to reflect the statistical properties of human writing at the model level, addressing perplexity, burstiness, and every other signal detectors look for simultaneously.'' \\
Humanize AI &
``Get writing that sounds human.'' & ``The Humanize AI text encompasses various elements such as natural language usage, empathy, personalization, engagement, simplicity, and cultural sensitivity, all contributing to the conversion of AI text into natural, human-like content.'' \\
BypassGPT &
``convert AI text to human with high undetectability and quality'' & ``The language model of our AI humanizer has undergone a training process with over 200 million AI-generated and human-written texts.'' \\
Walter Writes AI &
``Make AI text sound like you wrote it.'' & Varies sentence length and tone \\
Phrasly &
``preserves your authentic voice while creating natural, engaging content that flows like genuine human writing'' & Proprietary models trained on 500k+ real human articles to eliminate robotic patterns and formulaic language \\
HumanizerPRO &
``get natural, human writing in seconds'' & Rewrites tone, rhythm, sentence variation, and transitions\\
\bottomrule
\end{tabularx}
\end{table}

\begin{table}[H]
\centering
\small
\caption{\textbf{Student-targeted marketing claims and AI tool suite membership of selected AI humanizer companies.} Three out of four selected AI humanizers market to students, and all are part of broader AI tool suites that include AI detectors.}
\label{tab:marketing_claims}
\begin{tabular}{@{}p{2cm}p{8cm}p{3.5cm}@{}}
\toprule
AI humanizer & Student-targeted and AI detector marketing claims & Part of AI tool suite? \\
\midrule
GPTHuman & Main page claims a 99.9\% success rate against leading AI detectors (August 2026). Main page claims to safeguard against AI detector false positives (December 2026). Blog posts target students with Turnitin as a focal point; the blog page has an ``Education'' tab. One blog post is titled ``GPTHuman: Best AI Humanizer to Bypass Turnitin.'' & Yes (detector + AI humanizer) \\[6pt]
Grammarly & Advertises the AI humanizer under a ``School writing'' tab. States the tool ``is not intended to bypass AI detectors'' and explicitly warns that using an AI humanizer to disguise AI use ``may be considered unethical and could constitute cheating or plagiarism'' in academic settings. & Yes (50+ AI tools, e.g., ``AI Letter of Resignation Writer'' and ``AI Slogan Generator'') \\
Quillbot & Says ``The Humanizer improves how your writing reads — it isn’t a tool for evading AI detection.'' Its ``for students'' page includes a paraphraser and grammar checker but does not feature the AI humanizer or detector.  & Yes (AI humanizer, chatbot, detector, image detector, and more) \\[6pt]
WriteHuman & Main page advertises use for those who ``want clean, natural-sounding writing that scores well on Turnitin, Originality, and GPTZero'' (August 2026). Main page provides humanness scores from eight AI detectors but not explicit wording (December 2026). Includes an ethics statement encouraging users to follow their institution's guidelines. & Yes (detector, AI humanizer, image detector, video detector) \\[6pt]

\bottomrule
\end{tabular}
\end{table}

\begin{table}[H]
\centering
\small
\caption{\textbf{Quillbot AI humanization mechanisms, as provided in their AI humanizer web interface.} Quillbot's AI humanizer interface lists six humanization mechanisms, including word substitution, structural changes, and AI signal replacement.}
\label{tab:quillbot_mechanisms}
\begin{tabularx}{\columnwidth}{@{}lX@{}}
\toprule
Mechanism & Description \\
\midrule
Changed words      & Original words are swapped with synonyms. \\
Structural changes & Sentence structure is modified by rearranging and altering clauses. \\
Detector score     & AI detection score is shown before and after humanization. \\
Tone analysis      & Tone is analyzed and compared before and after humanization. \\
Statistics         & Reports average words per sentence (↑), average syllables per word (↓), and readability (↑) before and after humanization. \\
AI signals         & Words and phrases that readers or AI detectors may associate with AI-generated writing; replacing them can make text sound more natural, but does not guarantee a lower AI score. \\
\bottomrule
\end{tabularx}
\end{table}

\begin{table}[H]
\centering
\small
\caption{\textbf{AI signals flagged by Quillbot in 100 ICE corpus samples, presented in order of appearance.} Quillbot flags 78 ``AI signals'' in ICE corpus samples, notably ``drug delivery systems'' and ``in weather''.}
\label{tab:quillbot_signals}
\begin{tabular}{@{}rlrl@{}}
\toprule
\# & Signal & \# & Signal \\
\midrule
1  & In order to             & 40 & The key points \\
2  & Even though             & 41 & To sum up \\
3  & In conclusion           & 42 & When it comes to \\
4  & Needless to say         & 43 & This study focuses on \\
5  & On the other hand       & 44 & Focal point \\
6  & Various factors such as & 45 & Into the complex \\
7  & To some extent          & 46 & In the field of \\
8  & With this in mind       & 47 & In the process of \\
9  & As a result             & 48 & Please note that \\
10 & In other words          & 49 & At the forefront of \\
11 & In light of this        & 50 & In the near future \\
12 & In closing              & 51 & Whole number \\
13 & Underscoring the        & 52 & Having said that \\
14 & Holistic approach       & 53 & You may want to \\
15 & By emphasizing the      & 54 & Keep in mind that \\
16 & In weather              & 55 & Am confident that \\
17 & This knowledge is       & 56 & Looking forward to hearing from you \\
18 & In the context of       & 57 & Learning experience for \\
19 & It is clear that        & 58 & Enhance customer \\
20 & Due to the fact that    & 59 & Dive into \\
21 & The study focuses on    & 60 & With regard to \\
22 & Historical development of & 61 & It is possible that \\
23 & Importance of this subject & 62 & To apply their \\
24 & In short                & 63 & A more nuanced \\
25 & Various stakeholders    & 64 & By doing \\
26 & With respect to         & 65 & Theoretical foundations \\
27 & My academic             & 66 & Let me know if you have \\
28 & On the contrary         & 67 & As we examine \\
29 & That being said         & 68 & In areas such as \\
30 & Cornerstone of          & 69 & I am eager to \\
31 & In contrast             & 70 & To illustrate \\
32 & This suggests that      & 71 & We will discuss \\
33 & The purpose of this     & 72 & Given that \\
34 & In the realm of         & 73 & Gained significant \\
35 & In reference to         & 74 & Is a testament to \\
36 & Laid the groundwork for & 75 & Generally speaking \\
37 & That cater to           & 76 & With the exception of \\
38 & It is evident that      & 77 & Seamless integration \\
39 & That transcends         & 78 & Drug delivery systems \\
\bottomrule
\end{tabular}
\end{table}

\begin{figure}[H]
    \centering
    \includegraphics[width=1\linewidth]{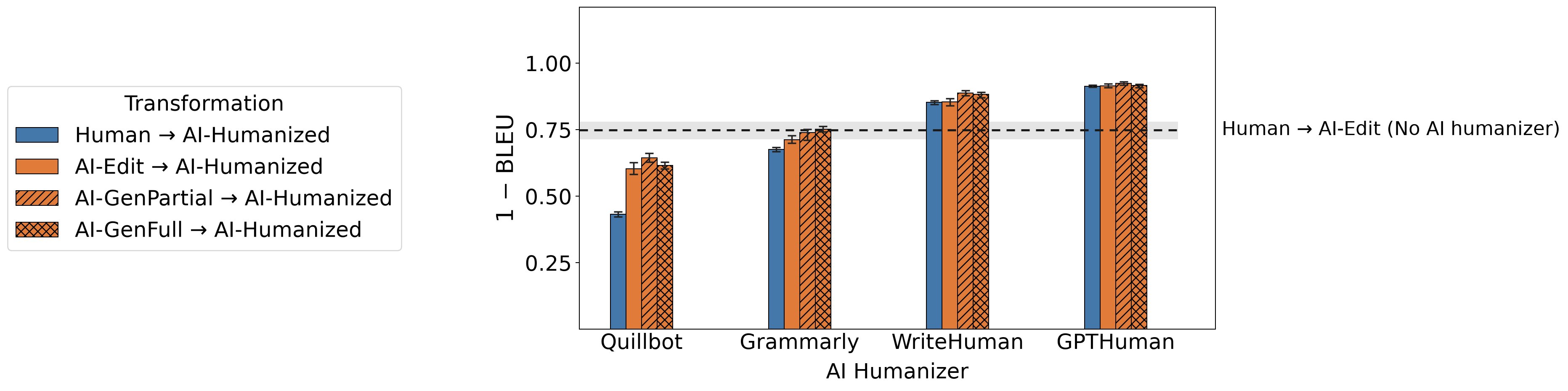}
    \caption{\textbf{$1 - \text{BLEU-4}$ between input and AI-humanized texts across four AI humanizers and four levels of AI intervention, using BLEU rather than Levenshtein distance.} BLEU-based metric shows the same pattern as Levenshtein distance, with WriteHuman and GPTHuman introducing the greatest modification.}
    \label{fig:appendix_editdistance}
\end{figure}

\begin{table}[t]
\centering
\small
\setlength{\tabcolsep}{4pt}
\begin{tabular}{lrcc}
\toprule
Text & Texts & Accuracy (\%) & $\Delta$ from Human (pts) \\
\midrule
\multicolumn{4}{l}{\textit{All seven varieties (7 classes, chance 14.3\%)}} \\
Human                   & 177 & 59.9 {\scriptsize[52.5, 66.7]} & --- \\
AI-humanized            & 708 & 51.4 {\scriptsize[46.8, 56.2]} & $-$8.5 {\scriptsize[$-$15.5, $-$0.6]} \\
\quad GPTHuman          & 177 & 52.0 {\scriptsize[44.6, 59.9]} & $-$7.9 {\scriptsize[$-$18.1, 2.8]} \\
\quad Grammarly         & 177 & 54.8 {\scriptsize[47.5, 62.1]} & $-$5.1 {\scriptsize[$-$14.1, 4.0]} \\
\quad Quillbot          & 177 & 51.4 {\scriptsize[44.1, 58.8]} & $-$8.5 {\scriptsize[$-$16.9, 0.6]} \\
\quad WriteHuman        & 177 & 47.5 {\scriptsize[40.1, 54.8]} & $-$12.4 {\scriptsize[$-$21.5, $-$2.8]} \\
\midrule
\multicolumn{4}{l}{\textit{ICE only: Jamaican, Nigerian, Philippine, American (4 classes, chance 25\%)}} \\
Human                   & 95  & 72.6 {\scriptsize[63.2, 81.1]} & --- \\
AI-humanized            & 380 & 59.7 {\scriptsize[52.6, 66.6]} & $-$12.9 {\scriptsize[$-$21.8, $-$4.7]} \\
\quad GPTHuman          & 95  & 61.1 {\scriptsize[51.6, 70.5]} & $-$11.6 {\scriptsize[$-$23.2, 0.0]} \\
\quad Grammarly         & 95  & 61.1 {\scriptsize[51.6, 71.6]} & $-$11.6 {\scriptsize[$-$22.1, $-$1.1]} \\
\quad Quillbot          & 95  & 65.3 {\scriptsize[55.8, 74.7]} & $-$7.4 {\scriptsize[$-$17.9, 2.1]} \\
\quad WriteHuman        & 95  & 51.6 {\scriptsize[42.1, 61.1]} & $-$21.1 {\scriptsize[$-$31.6, $-$10.5]} \\
\midrule
\multicolumn{4}{l}{\textit{ETS only: Chinese, Indian, Turkish (3 classes, chance 33.3\%)}} \\
Human                   & 58  & 56.9 {\scriptsize[44.8, 69.0]} & --- \\
AI-humanized            & 232 & 53.9 {\scriptsize[46.1, 61.2]} & $-$3.0 {\scriptsize[$-$15.5, 10.3]} \\
\quad GPTHuman          & 58  & 48.3 {\scriptsize[36.2, 60.3]} & $-$8.6 {\scriptsize[$-$24.1, 6.9]} \\
\quad Grammarly         & 58  & 63.8 {\scriptsize[51.7, 75.9]} & 6.9 {\scriptsize[$-$10.3, 22.4]} \\
\quad Quillbot          & 58  & 53.4 {\scriptsize[41.4, 65.5]} & $-$3.4 {\scriptsize[$-$19.0, 10.3]} \\
\quad WriteHuman        & 58  & 50.0 {\scriptsize[37.9, 62.1]} & $-$6.9 {\scriptsize[$-$24.1, 10.3]} \\
\bottomrule
\end{tabular}
\caption{\textbf{AI humanization reduces English variety classification accuracy clearly among ICE varieties, with smaller change among ETS varieties.}
Each block compares an English variety classifier on human-written texts with one on the AI-humanized versions of those same texts.
Each classifier is a logistic regression on style embeddings of~\citet{wegmann2022}, trained and tested within its set of texts (5-fold cross-validation, folds grouped by source document, class-balanced).}
\label{tab:variety-drop}
\end{table}

\begin{table}[t]
\centering
\small
\begin{tabular}{lr lr lr lr}
\toprule
\multicolumn{2}{c}{GPTHuman} &
\multicolumn{2}{c}{Grammarly} &
\multicolumn{2}{c}{Quillbot} &
\multicolumn{2}{c}{WriteHuman} \\
\cmidrule(lr){1-2} \cmidrule(lr){3-4} \cmidrule(lr){5-6} \cmidrule(lr){7-8}
Word & $\hat{\delta}$ & Word & $\hat{\delta}$ & Word & $\hat{\delta}$ & Word & $\hat{\delta}$ \\
\midrule
\textbf{put}        & 37.96 & since       & 22.28 & summarize  & 9.02 & however      & 6.93 \\
matter     & 18.18 & although    & 12.56 & often      & 5.73 & adults       & 6.50 \\
one        & 17.91 & order       & 12.07 & know       & 5.38 & lot          & 6.01 \\
see        & 12.92 & number      & 11.13 & think      & 5.33 & people       & 5.78 \\
\textbf{putting}    & 12.10 & moreover    & 10.77 & lot        & 4.99 & multiple     & 5.38 \\
yet        & 11.17 & result      & 10.62 & like       & 4.95 & many         & 5.05 \\
\textbf{puts}       &  9.09 & though      &  9.45 & sometimes  & 4.92 & automobiles  & 5.03 \\
left       &  8.54 & sum         &  9.33 & want       & 4.75 & create       & 5.02 \\
forward    &  7.83 & \textbf{carry}       &  9.03 & contrast   & 4.63 & additionally & 5.00 \\
made       &  7.82 & deal        &  7.81 & regards    & 4.61 & believe      & 4.97 \\
way        &  7.80 & great       &  7.75 & really     & 4.60 & fulfill      & 4.91 \\
hard       &  7.76 & \textbf{carrying}    &  7.62 & \textbf{nite}       & 4.52 & definitely   & 4.87 \\
come       &  7.50 & usually     &  7.46 & big        & 4.47 & students     & 4.87 \\
simply     &  7.42 & \textbf{travelling}  &  7.44 & \textbf{busses}     & 4.33 & helps        & 4.74 \\
well       &  7.41 & therefore   &  7.31 & totally    & 4.30 & ads          & 4.62 \\
kind       &  7.36 & nevertheless&  7.27 & \textbf{advertize}  & 4.20 & goal         & 4.47 \\
end        &  7.32 & able        &  7.03 & cars       & 4.17 & travel       & 4.44 \\
set        &  7.30 & people      &  7.00 & people     & 4.12 & engage       & 4.39 \\
find       &  7.28 & enables     &  6.92 & fun        & 4.09 & addition     & 4.30 \\
comes      &  7.24 & nowadays    &  6.73 & besides    & 4.04 & think        & 4.29 \\
making     &  7.11 & \textbf{n't}         &  6.72 & may        & 4.01 & community    & 4.27 \\
notion     &  6.98 & generally   &  6.59 & finally    & 3.95 & transportation & 4.24 \\
inclined   &  6.69 & thus        &  6.27 & try        & 3.91 & include      & 4.17 \\
hardly     &  6.67 & carried     &  6.13 & dont       & 3.90 & advancements & 4.16 \\
argue      &  6.65 & concerning  &  6.10 & \textbf{everyplace} & 3.85 & appreciate   & 4.12 \\
case       &  6.59 & might       &  5.99 & \textbf{vise}       & 3.75 & continue     & 4.04 \\
would      &  6.55 & achieve     &  5.92 & today      & 3.71 & due          & 3.95 \\
fine       &  6.47 & obtained    &  5.91 & learn      & 3.67 & help         & 3.84 \\
view       &  6.20 & difficulties&  5.83 & \textbf{etc}        & 3.66 & less         & 3.84 \\
holds      &  6.16 & rather      &  5.82 & many       & 3.53 & focused      & 3.78 \\
\bottomrule
\end{tabular}
\caption{\textbf{Top words characterizing each AI humanizer tool relative to the other three tools pooled}, measured by \citet{monroe2008} log-odds-ratio
($\hat{\delta}$) with informative Dirichlet prior. Each AI humanizer tool is characterized by a distinct set of overrepresented words relative to the other three tools. Positive values indicate words overrepresented in an AI humanizer's output. Notable words are bolded.}
\label{tab:logodds_tools}
\end{table}

\end{document}